\documentclass[11pt]{article}

\usepackage[preprint]{acl}
\usepackage{times}
\usepackage{latexsym}
\usepackage[T1]{fontenc}
\usepackage[utf8]{inputenc}
\usepackage{microtype}
\usepackage{inconsolata}
\usepackage{amsmath}
\usepackage{amssymb}
\usepackage{amsthm}
\usepackage{booktabs}
\usepackage{graphicx}
\usepackage{xcolor}
\usepackage{enumitem}
\usepackage{xspace}
\usepackage{tikz}
\usetikzlibrary{arrows.meta,calc,positioning}
\usepackage{algorithm}
\usepackage{algpseudocode}

\newtheorem{proposition}{Proposition}
\newcommand{\method}{\textup{\textsc{Facet}}\xspace}
\newcommand{\Fh}{\widehat F}
\newcommand{\Ft}{\widetilde F}

\title{\method: Query-Anchored Tangent Summaries of Skipped Chunks for
Long-Context Attention}

\author{
Yuchen Wang$^{1}$,
Qisong Li$^{1}$,
Xinyi Cao$^{2}$,
Zihan Liu$^{2}$,
Ming Zhang$^{1}$\\
$^{1}$School of Computer Science and Artificial Intelligence, Wuhan University of Technology\\
$^{2}$School of Artificial Intelligence, Beijing Normal University
}

\begin{document}
\maketitle

\begin{abstract}
Hybrid sparse attention keeps skipped chunks visible through summaries, but
summaries built from key statistics are Taylor expansions of a chunk's
log-partition around the zero query, far from real queries.  We present \method,
which expands each chunk's log-partition around an anchor query near the queries
that use it.  One exact attention row per query block gives every chunk the
anchor's log-mass, tilted mean key and value, and curvature along the block's
main query directions, from which every query of the block follows by a
second-order expansion.  Convexity yields a bracket at no extra cost: tangent
planes bound the log-mass from below, a curvature bound bounds it from above, and
the width shrinks with the squared distance to the nearest anchor; a second-order
remainder bounds the value error.  The brackets give a per-row output-error bound
that decides which chunks to compute exactly.  On Llama-3.1-8B-Instruct, \method
cuts the log-mass error of zero-query summaries from 0.091 to 0.014, beats them by
1.0 point on RULER-64K at equal cost, and stays within 0.2 points of dense attention
at a 2.15$\times$ prefill speedup while bounding the output error of every row by
0.20.
\end{abstract}

\section{Introduction}
\label{sec:intro}

\begin{figure*}[t]
\centering
\resizebox{\textwidth}{!}{\input{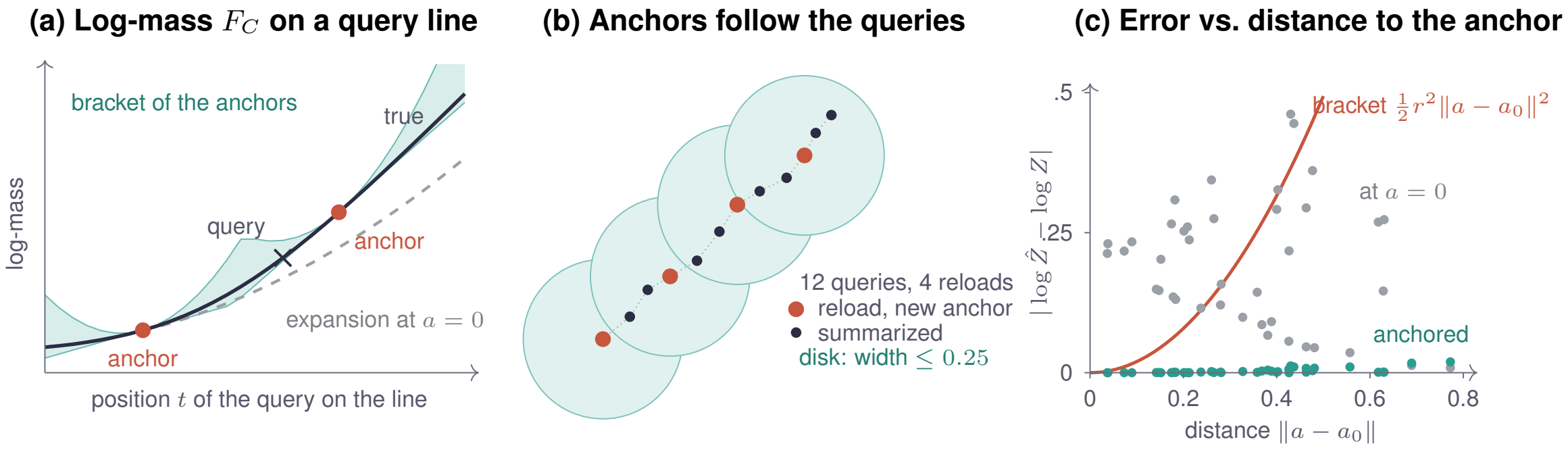}}
\caption{\method on the toy chunk of Appendix~\ref{app:example}: seven
clustered keys and one outlier key in two dimensions.  \textbf{(a)}~The chunk's
log-mass $F_C$ along a line of queries.  The second-order expansion at the zero
query, which is what key-moment summaries compute, drifts away from $F_C$ as
the query moves; the tangent planes and curvature bounds at two anchors bracket
$F_C$ (shaded), and the bracket closes at each anchor.  \textbf{(b)}~During
decoding, a query that falls outside every anchor's disk is reloaded exactly
and becomes a new anchor; 12 queries cause 4 reloads, and every other query is
summarized with a bracket narrower than 0.25.  \textbf{(c)}~For 40 queries
around one anchor, the error of the anchored expansion stays below the bracket
$\frac12r^2\lVert a-a_0\rVert^2$ and near zero, while the expansion at the
zero query errs by up to 0.46 at any distance.}
\label{fig:overview}
\end{figure*}

Long-context inference spends most of its prefill in attention, and on
memory-constrained hardware the key--value cache limits how much context fits.
Exact kernels reduce memory traffic but not the quadratic arithmetic
\citep{dao2022flashattention,dao2024flashattention2}, so dynamic sparse
attention computes only selected query--key pairs: MInference and block-sparse
attention select structured patterns or blocks
\citep{jiang2024minference,hanlab2024blocksparse}, and DHSA routes each query
block to content-aware chunks \citep{xionglong}.  A chunk that is not selected
receives no attention at all, so a routing miss removes evidence.  Hybrid
attention avoids this by keeping skipped chunks visible through summaries that
enter the same softmax as the exact keys, as in hierarchical and compressed
attention \citep{zhu2021htransformer,yuan2025nsa} and in recent summaries that
add second-order key statistics \citep{tian2026cobs,li2026momentkv}.

These summaries share a blind spot.  For a scaled query $a$, the log-mass of a
chunk $C$ is its log-partition function $F_C(a)=\log\sum_{j\in C}e^{a^\top k_j}$.
A summary computed from the keys alone, without reference to any query, can
only describe $F_C$ around $a=0$: the mean key gives the first-order expansion
$\log n+a^\top\bar k$, and a key covariance adds the second-order term.  Real
queries are far from zero, and the error of such an expansion grows with the
cube of the query's norm.  The keys that dominate a chunk's attention, an outlier
aligned with the query or one cluster of a multi-topic chunk, are exactly the
ones that a zero-query expansion misjudges (Figure~\ref{fig:overview}a).

\method instead expands $F_C$ where the queries are.  Queries in a prefill
block are similar, so their mean is a natural \emph{anchor}.  One exact
attention row of the anchor against all keys gives, for every chunk, the anchor's
log-mass, the tilted mean key and value under the anchor's attention, and, with a
few more projections, the curvature along the block's main query directions.
Every other query of the block then gets its chunk log-masses and values from a
second-order expansion around the anchor, whose error grows with the cube of the
distance to the anchor rather than of the query's norm.  The tilted moments at the
anchor already weight each key by its relevance to the block, so an outlier that
the block attends to is counted at its true weight without being stored apart.

Expanding at an anchor also brings guarantees.  The log-partition is convex, so
the tangent plane at any anchor is a lower bound on $F_C$ everywhere, and the
curvature of $F_C$ is at most the squared radius of the chunk, which gives an upper
bound.  The resulting bracket has width $\frac12r^2\lVert a-a_0\rVert^2$, which
vanishes at the anchor, while brackets that rest on the chunk radius alone grow
linearly with the query's norm.  The value expansion has a second-order remainder of the same kind, so the value
error bound also closes at the anchor.

On Llama-3.1-8B-Instruct, anchored summaries reduce the mean log-mass error of
summaries expanded at the zero query from 0.091 to 0.014, and at the same exact density
they raise RULER-64K from 80.9 to 82.2 and needle retrieval at 128K tokens from 95.8
to 97.9, within 0.2 points of dense attention; a zero-query summary given the same
total compute reaches 81.2.  Refining until
the output-error bound of every row falls below 0.20 computes 30.7\% of attention
exactly and runs 2.15$\times$ faster than dense attention; DHSA is faster, at
2.48$\times$, but 1.4 points lower on RULER-64K.  During decoding from a CPU-offloaded
128K-token cache, anchor bundles keep PG19 perplexity within 0.04 of exact attention
at 8.7 tokens per second, against 5.7 for Quest.

Our contributions are:
\begin{itemize}[leftmargin=*,nosep]
  \item \textbf{Anchored tangent summaries.}  A second-order expansion of each
  chunk's log-partition around an anchor query, computed from one exact row per
  query block, whose error scales with the cube of the distance to the anchor.
  \item \textbf{Convex brackets.}  Tangent lower bounds and curvature upper bounds
  that hold for any chunk, with width quadratic in the distance to the nearest
  anchor, and a second-order bound on the value error;
  both enter a decomposable output-error bound that ranks chunks for refinement.
  \item \textbf{Anchor placement as covering.}  Farthest-point anchors bound the
  worst bracket over a query set within a factor four of what any placement of the
  same number of anchors can guarantee.
  \item \textbf{Anchor bundles for decoding.}  Cold chunks release their tokens and
  keep a bundle of anchors; a query outside the bundle is reloaded and joins it, so
  the number of reloads per chunk is bounded by a packing number of the queries it
  sees, not by the number of decoding steps.
\end{itemize}

\section{Preliminaries}
\label{sec:prelim}

\paragraph{Chunks and hybrid attention.}
For a query $q$ of head dimension $d$, let $a=q/\sqrt d$.  Keys are partitioned
into chunks; we use the semantic chunks of DHSA \citep{xionglong}, and queries are
processed in blocks of $b$ positions.  For a chunk $C$ of $n$ keys with values
$v_j$, write
\[
  F_C(a)=\log\sum_{j\in C}e^{a^\top k_j},\quad
  \bar v_C(a)=\sum_{j\in C}w_j(a)\,v_j,
\]
with $w_j(a)=e^{a^\top k_j-F_C(a)}$ the attention of $a$ within the chunk.  The
attention output is a convex combination of chunk values $\bar v_C(a)$ with weights
proportional to $e^{F_C(a)}$.  Hybrid attention computes the sink, local window,
diagonal block, and some \emph{refined} chunks exactly, and represents each
remaining chunk by an estimate $(\Ft_C,\tilde v_C)$ of $(F_C,\bar v_C)$; all terms enter
one online softmax \citep{milakov2018online}, a summarized chunk as one term with
logit $\Ft_C$ and value $\tilde v_C$.

\paragraph{The log-partition.}
$F_C$ is convex and smooth.  Its gradient is the \emph{tilted mean} key
$\mu_C(a)=\sum_jw_j(a)k_j$ and its Hessian the \emph{tilted covariance}
$\Sigma_C(a)=\sum_jw_j(a)(k_j-\mu_C(a))(k_j-\mu_C(a))^\top$, the moments of the keys
under the exponential tilting by $a$ \citep{esscher1932probability,wainwright2008graphical}.
Let $\bar k$ be the plain mean key, $r=\max_j\lVert k_j-\bar k\rVert$ the radius of the
chunk, and $\bar v$ and $r^v$ the mean and radius of its values.  At $a=0$ the weighting
is uniform, so $F_C(0)=\log n$, $\mu_C(0)=\bar k$, and $\Sigma_C(0)$ is the plain key
covariance: a mean summary is the first-order Taylor expansion of $F_C$ at zero, and
adding the key covariance gives the second-order one.

\section{\method}
\label{sec:method}

\subsection{Anchored Expansion}
\label{sec:anchor}

An \emph{anchor} $a_0$ of chunk $C$ comes with the quantities
\[
  F_C(a_0),\ \ \mu_0=\mu_C(a_0),\ \ \bar v_0=\bar v_C(a_0),\ \ H_0,\ \ G_0,
\]
where, for an orthonormal basis $U\in\mathbb R^{d\times r_U}$ of query directions,
$H_0=U^\top\Sigma_C(a_0)U$ is the curvature along $U$ and
$G_0=\sum_jw_j(a_0)(v_j-\bar v_0)(k_j-\mu_0)^\top U$ the cross-covariance of values
and projected keys.  For a query $a=a_0+\Delta$ with $p=U^\top\Delta$, \method
estimates
\begin{align}
  \Fh_C(a)&=F_C(a_0)+\Delta^\top\mu_0+\tfrac12p^\top H_0p,\label{eq:fhat}\\
  \hat v_C(a)&=\bar v_0+G_0p.\label{eq:vhat}
\end{align}
Both are exact at the anchor, $\Fh_C$ matches $F_C$ to second order along $U$, and
$\hat v_C$ matches $\bar v_C$ to first order, since the derivative of the tilted
value is the tilted cross-covariance of values and keys.  Evaluating
Equations~\ref{eq:fhat} and~\ref{eq:vhat} costs $O(d+r_Ud_v)$ per query and
chunk once $p$ is known, against $O(nd)$ for the exact chunk.

\subsection{Convex Brackets}
\label{sec:bracket}

Let $\mathcal A_C$ be the anchors of chunk $C$ and $T_i(a)=F_C(a_i)+(a-a_i)^\top\mu_i$
the tangent plane at anchor $a_i$.  \method brackets the log-mass by
\begin{equation}
\begin{aligned}
  L_C(a)&=\max_{i\in\mathcal A_C}T_i(a),\\
  U_C(a)&=\min_{i\in\mathcal A_C}\Bigl(T_i(a)+\tfrac12r^2\lVert a-a_i\rVert^2\Bigr).
\end{aligned}
\label{eq:bracket}
\end{equation}
The lower end holds because $F_C$ is convex, and the upper end because the tilted
variance of $u^\top k$ for a unit vector $u$ is at most $r^2$, so the curvature of
$F_C$ never exceeds $r^2$ (Proposition~\ref{prop:bracket}).  The estimate from the
nearest anchor $i$ is clipped to the bracket, $\Ft_C=\min(\max(\Fh_C,L_C),U_C)$, so
its error is at most the width $\delta_C(a)=U_C(a)-L_C(a)$.

For the value, write $\Delta=\Delta_U+\Delta_\perp$.  The second derivative of the tilted
value along $\Delta$ is a third mixed central moment of values and keys, at most
$2r^vr^2\lVert\Delta\rVert^2$, and the part of the first-order term outside the span of
$U$, which $G_i$ does not capture, is at most $2r^vr\lVert\Delta_\perp\rVert$.  This gives
the second-order remainder bound
\begin{equation}
  \varepsilon^G_C(a)=r^vr^2\lVert\Delta\rVert^2+2r^vr\lVert\Delta_\perp\rVert .
  \label{eq:epsg}
\end{equation}
\method projects $\hat v_C$ onto the ball of radius $r^v$ around $\bar v$, which contains
$\bar v_C(a)$, and charges the value
\begin{equation}
  \varepsilon_C(a)=\min\bigl(2r^v,\ \varepsilon^G_C(a)\bigr).
  \label{eq:eps}
\end{equation}
The bracket also bounds the value directly: the gap $F_C(a)-T_i(a)$ is the
Kullback--Leibler divergence from the anchor's attention within the chunk to the
query's, so by Pinsker's inequality \citep{cover2006elements}
\begin{equation}
\begin{aligned}
  \lVert\bar v_C(a)-\bar v_0\rVert&\le\rho_C(a),\\
  \rho_C(a)&=2r^v\sqrt{\tfrac12\bigl(U_C(a)-T_i(a)\bigr)}.
\end{aligned}
  \label{eq:vbound}
\end{equation}
This bound is only first order in the distance to the anchor, and \method does not use
it by default.

\subsection{Anchors in Prefill}
\label{sec:prefill}

For each query block and key--value head, \method takes the mean of the block's
scaled queries as the anchor $a_0$ and the top $r_U$ principal directions of the
block's query deviations as $U$.  One exact row of $a_0$ against all causal keys
gives $F_C(a_0)$, $\mu_0$, and $\bar v_0$ for every chunk; projecting the keys on $U$
gives $H_0$ and $G_0$.  In units of one exact row of attention, this costs
about $r_U+\frac32$ rows per block, a fraction $(r_U+\frac32)/b$ of the block's
dense attention, and it replaces both summary construction and routing: the
anchor row scores every chunk for the block exactly.  By default, a block uses only its own anchor; a variant also keeps up to four anchors
of earlier blocks for each chunk and uses the nearest one (Section~\ref{sec:decode}).

\subsection{Error-Guided Refinement}
\label{sec:refine}

For a query block, each summarized chunk receives the cost
\begin{equation}
  \beta_C=\hat\pi_C\,\varepsilon_C+2R\,\frac{e^{\Ft_C}\bigl(e^{\delta_C}-1\bigr)}{Z^{\mathrm{lo}}},
  \label{eq:beta}
\end{equation}
the maximum over the block's queries, where $\hat\pi_C$ is the chunk's weight in the
hybrid softmax, $R$ the largest value norm, and
$Z^{\mathrm{lo}}=\sum_{j\in\mathcal E}e^{a^\top k_j}+\sum_{C\in\mathcal S}e^{L_C}$ a lower
bound on the total mass over the exact set $\mathcal E$ and summarized set
$\mathcal S$.  Proposition~\ref{prop:error} shows that $\sum_C\beta_C$ bounds the
output error.  \method refines chunks in decreasing order of $\beta_C$ until the sum falls below a
tolerance $\eta$.  This is the only stopping rule: if the sum stays above $\eta$,
refinement continues, down to computing every chunk exactly, so every query row
satisfies $\lVert o-\hat o\rVert\le\eta$.
Algorithm~\ref{alg:facet} summarizes prefill.

\begin{algorithm}[t]
\caption{\method for one query block and head.}
\label{alg:facet}
\small
\begin{algorithmic}[1]
\State $a_0\gets$ mean scaled query; $U\gets$ top-$r_U$ query directions
\State one exact row of $a_0$; for every chunk store $F_C(a_0),\mu_0,\bar v_0,H_0,G_0$
\State $\mathcal E\gets$ sink, local window, diagonal block; $\mathcal S\gets$ other chunks
\For{$C\in\mathcal S$} compute $\Ft_C,\tilde v_C,\delta_C,\varepsilon_C,\beta_C$
\EndFor
\While{$\mathcal S\neq\emptyset$ \textbf{and} $\sum_{C\in\mathcal S}\beta_C>\eta$}
  \State move $\arg\max_C\beta_C$ from $\mathcal S$ to $\mathcal E$
\EndWhile
\State one online softmax over $\mathcal E$ and the estimates of $\mathcal S$
\end{algorithmic}
\end{algorithm}

\subsection{Anchor Bundles for Decoding}
\label{sec:decode}

During decoding, a chunk that has not been refined for a number of steps becomes
\emph{cold}: its key--value tokens move to CPU memory, and it keeps a bundle of
anchors on the GPU together with $\bar v$, $r$, and $r^v$.  The bundle starts from
the prefill anchors of the query blocks that followed the chunk, of which \method
keeps $A$ chosen by farthest-point selection in query space
\citep{gonzalez1985clustering}.  A decoding query whose nearest anchor is within
distance $\rho$, so that its bracket is at most $\frac12r^2\rho^2$, uses the
chunk's estimate.  Otherwise, the chunk's tokens are reloaded and attended
exactly, and the query becomes a new anchor at no extra cost, since its exact row
over the chunk yields all anchor quantities; the bundle then drops its oldest
anchor if it is full.  In a summary-only mode, nothing is reloaded and the clipped
estimate of the nearest anchor is used.  An anchor occupies about $(3+r_U)d$
values, so a bundle of $A$ anchors of a 256-token chunk with $r_U=2$ takes about
$5A/512$ of the chunk's key--value cache, 3.9\% for $A=4$.

\begin{table*}[t]
\centering
\small
\setlength{\tabcolsep}{3.5pt}
\begin{tabular}{lrrrrrrr}
\toprule
Method & RULER-64K & NIAH-128K & LongBench & PG19 PPL$\downarrow$ & Exact dens. & Eff.\ dens. & Speedup \\
\midrule
Dense & 82.4 & 98.1 & 44.8 & 6.82 & 100\% & 100\% & 1.00$\times$ \\
Block-sparse, 25\% & 78.3 & 91.7 & 42.6 & 7.19 & 25.0\% & 25.0\% & 2.74$\times$ \\
MInference & 79.8 & 92.4 & 43.3 & 7.14 & 25.0\% & 27.1\% & 2.62$\times$ \\
DHSA, 25\% & 80.8 & 96.2 & 43.9 & 6.99 & 25.0\% & 26.4\% & 2.48$\times$ \\
Zero-query 2nd order, native & 80.9 & 95.8 & 43.9 & 7.00 & 30.7\% & 32.4\% & 2.08$\times$ \\
Zero-query 2nd order, matched & 81.2 & 96.7 & 44.1 & 6.94 & 33.2\% & 34.9\% & 2.18$\times$ \\
\method, $\eta=0.20$ & 82.2 & 97.9 & 44.6 & 6.85 & 30.7\% & 34.9\% & 2.15$\times$ \\
\bottomrule
\end{tabular}
\caption{Main results on Llama-3.1-8B-Instruct.  The native zero-query summary uses
the exact density of \method and its own, lower overhead; the matched one refines more
chunks to reach the effective density of \method.  Effective density adds anchor rows,
summary construction and evaluation, and routing to exact density; speedup is in TTFT
over dense attention on 100 RULER-64K prompts at batch size 1.}
\label{tab:main}
\end{table*}

\section{Analysis}
\label{sec:analysis}

Proofs are in Appendix~\ref{app:proofs}.

\begin{proposition}[Local accuracy]
\label{prop:local}
For $a=a_0+\Delta$, write $\Delta=\Delta_U+\Delta_\perp$ with $\Delta_U$ in the span of
$U$.  Then
\[
\begin{aligned}
  &|\Fh_C(a)-F_C(a)|\le\tfrac13r^3\lVert\Delta\rVert^3\\
  &\ +r^2\lVert\Delta_\perp\rVert\bigl(\lVert\Delta_U\rVert+\tfrac12\lVert\Delta_\perp\rVert\bigr).
\end{aligned}
\]
The second-order expansion at the zero query has error at most
$\frac13r^3\lVert a\rVert^3$.
\end{proposition}

\noindent
Both bounds have the same form, with the distance to the anchor in place of the
query's norm.  Queries of a block lie close to their mean, while their norm is
large, so the anchored error is smaller by the cube of their ratio.  The bounds
use only the chunk radius and are loose for a well-clustered chunk with one
outlier, where the anchored expansion is far more accurate than they suggest
(Figure~\ref{fig:overview}c).

\begin{proposition}[Convex bracket]
\label{prop:bracket}
For any chunk, any anchors, and any query, $L_C(a)\le F_C(a)\le U_C(a)$,
\[
  U_C(a)-L_C(a)\le\tfrac12r^2\min_{i\in\mathcal A_C}\lVert a-a_i\rVert^2,
\]
$|\Ft_C(a)-F_C(a)|\le\delta_C(a)$, and the projected value satisfies
$\lVert\tilde v_C(a)-\bar v_C(a)\rVert\le\varepsilon_C(a)$.
\end{proposition}

\noindent
No distributional assumption is involved, and the width depends on the query only
through its distance to the nearest anchor.  A bracket built from the chunk radius
around the mean key, $\log n+a^\top\bar k\le F_C(a)\le\log n+a^\top\bar k+\lVert a\rVert r$,
has width $\lVert a\rVert r$; the anchored bracket is narrower whenever
$\lVert a-a_i\rVert<\sqrt{2\lVert a\rVert/r}$.

\begin{proposition}[Decomposable output error]
\label{prop:error}
Let $\hat o$ be the hybrid output with the clipped estimates and projected values
of the summarized chunks.  For every query,
$\lVert o-\hat o\rVert\le\sum_{C\in\mathcal S}\beta_C$ with $\beta_C$ from
Equation~\ref{eq:beta}.
\end{proposition}

\noindent
Each term vanishes when its chunk is refined, so greedy refinement by $\beta_C$
removes the largest terms first.  Because the brackets close at the anchor,
$\delta_C$ and $\varepsilon_C$ are small for chunks whose queries are near it, which
is what makes a tolerance on $\sum_C\beta_C$ affordable.

\begin{proposition}[Anchor placement]
\label{prop:cover}
(i)~For a finite query set $Q$ and $A$ anchors chosen from $Q$ by farthest-point
selection, $\max_{a\in Q}\delta_C(a)\le2r^2\rho_A^{\star2}$, where $\rho_A^\star$ is the
smallest radius with which $A$ balls can cover $Q$; no choice of $A$ anchors
guarantees less than the width bound $\frac12r^2\rho_A^{\star2}$.  (ii)~Under the
decoding rule of Section~\ref{sec:decode} without dropping anchors, every summarized
query has $\delta_C\le\frac12r^2\rho^2$, and the number of reloads of a chunk is at
most the largest number of its queries that are pairwise more than $\rho$ apart.
\end{proposition}

\noindent
Part~(ii) bounds reloads by the geometry of the queries a chunk sees, not by the
number of decoding steps: queries that revisit a region already covered by the
bundle cost nothing.

\paragraph{Cost.}
Per query block, the anchor row and projections cost about $(r_U+\frac32)/b$ of the
block's dense attention, and evaluating the estimates and brackets costs $O(d+r_Ud_v)$
per query and summarized chunk, plus $O(|\mathcal A_C|d)$ for the bracket.  Unlike
summaries built from key statistics, no construction pass over the keys is needed
before prefill, and no separate router is needed, because the anchor row already
scores every chunk.

\begin{figure*}[t]
\centering
\includegraphics[width=\textwidth]{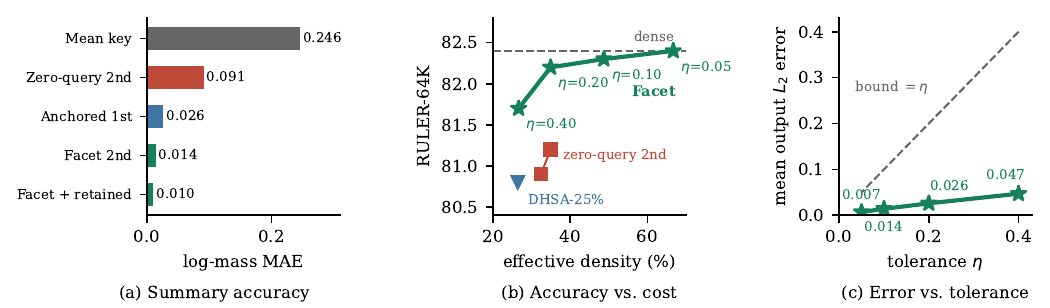}
\caption{\textbf{(a)}~Mean absolute log-mass error of chunk summaries on two million
query--chunk pairs.  \textbf{(b)}~RULER-64K against effective density as the
tolerance $\eta$ varies, with DHSA and the native and matched zero-query summaries for reference.
\textbf{(c)}~Mean output $L_2$ error against the tolerance on the bound of
Proposition~\ref{prop:error}.  Values are in Appendix~\ref{app:results}.}
\label{fig:results}
\end{figure*}

\section{Experiments}
\label{sec:experiments}

\subsection{Setup}
\label{sec:setup}

\paragraph{Model and configuration.}
We use Llama-3.1-8B-Instruct \citep{dubey2024llama} on one A100-80GB GPU.  Query
blocks have $b=128$ positions and semantic chunks 256 tokens.  \method uses $r_U=2$
query directions, so the anchor row and projections cost $(r_U+1.5)/b=3.5/128=2.73\%$
of dense attention, and it refines chunks until the output-error bound falls below
the tolerance $\eta=0.20$.  Decoding bundles hold $A=4$ anchors.

\paragraph{Benchmarks and metrics.}
We report RULER at 64K tokens \citep{hsiehruler}, needle retrieval at 128K tokens
\citep{kamradt2023needle}, LongBench at its native lengths \citep{bai2023longbench},
and perplexity on PG19 \citep{rae2020compressive} with 64K-token contexts, over three
seeds, which control the generated RULER instances, the needle positions and
distractors, and the sampled PG19 windows; LongBench is fixed and run once.  TTFT is
measured on 100 RULER-64K prompts at batch size 1.  \emph{Exact density} is the share of causal query--key pairs computed
exactly; \emph{effective density} adds each method's other attention work: for \method,
2.73\% for the anchor rows and projections and 1.47\% for summary evaluation, so
$30.7+2.73+1.47=34.9\%$ at $\eta=0.20$; for the baselines, their routing, pattern
estimation, or summary construction.  TTFT speedup is measured against dense attention.

\paragraph{Baselines.}
We compare with dense attention computed by FlashAttention-2
\citep{dao2024flashattention2}, block-sparse attention at 25\% density
\citep{hanlab2024blocksparse}, MInference \citep{jiang2024minference}, and DHSA at 25\%
density \citep{xionglong}.  The \emph{zero-query second-order summary} uses the same
chunks, hybrid softmax, and exact sink, local, and diagonal sets as \method, but
summarizes each chunk by its mean key and a rank-2 key covariance along the chunk's two
leading key directions, the second-order expansion of $F_C$ at $a=0$
(Section~\ref{sec:prelim}), without separate outliers.  Its native configuration uses
the exact density of \method, at an effective density of
$30.7+0.18+1.50=32.4\%$ for moment construction and evaluation; the matched
configuration refines more chunks to reach 34.9\%.  Decoding runs on 128K-token PG19
contexts, generating 256 tokens with a 4GB GPU cache of exact chunks, against dense
attention over a CPU-offloaded cache, InfLLM \citep{xiao2024infllm}, Quest
\citep{tang2024quest}, and the zero-query summary in summary-only mode.

\subsection{Main Results}
\label{sec:main}

Table~\ref{tab:main} gives the results.  At the same exact density of 30.7\%, \method improves on the native zero-query
summary by 1.3 points on RULER-64K, 2.1 on NIAH-128K, and 0.7 on LongBench, lowers PG19
perplexity from 7.00 to 6.85, and is slightly faster, 2.15$\times$ against
2.08$\times$, although it spends 2.5 more points of effective density.  Given the same
effective density of 34.9\%, the zero-query summary refines more chunks and reaches 81.2
on RULER-64K, 96.7 on NIAH-128K, and 44.1 on LongBench, still 1.0, 1.2, and 0.5 points
below \method, with perplexity 6.94 against 6.85; it is slightly faster than \method,
2.18$\times$ against 2.15$\times$, since its moment summaries need no anchor rows.  It stays within 0.2 points of dense attention on the three accuracy
benchmarks, with perplexity 0.03 higher.  The native zero-query summary, despite computing 5.7 more points of attention exactly,
barely improves on DHSA on RULER-64K (80.9 against 80.8) and falls below it on needle
retrieval (95.8 against 96.2), consistent with an expansion at zero
misjudging the few keys that dominate a needle chunk.  Against DHSA, \method gains
1.4 points on RULER-64K and 1.7 on NIAH-128K for 8.5 more points of effective density,
and it is slower, 2.15$\times$ against 2.48$\times$; block-sparse attention is the
fastest, at 2.74$\times$, and loses 4.1 points on RULER-64K.

\subsection{Summary Accuracy and Brackets}
\label{sec:accuracy}

Figure~\ref{fig:results}a measures the summaries directly on two million query--chunk
pairs, sampled from the 100 RULER-64K prompts stratified by layer, head, query block,
and chunk (Table~\ref{tab:accuracy}).  The mean key has a mean absolute log-mass error of
0.246, and adding the key covariance at the zero query lowers it to 0.091.  Moving the
expansion to the anchor matters more than adding its second-order term: the anchored
first-order expansion, a tangent plane alone, reaches 0.026, and the second-order
expansion of \method 0.014.  Keeping earlier anchors of the chunk lowers it to 0.010 and
the largest error from 1.84 for the mean key to 0.08.  The relative error of the chunk
value falls in the same order, from 17.3\% to 2.6\%.  The brackets contain the true
log-mass in all two million pairs, as Proposition~\ref{prop:bracket} requires.

\subsection{Error-Tolerance Refinement}
\label{sec:tolerance}

Figure~\ref{fig:results}b,c varies the tolerance (Table~\ref{tab:scan}).  Tightening
$\eta$ from 0.40 to 0.05 raises exact density from 22.4\% to 62.8\% and RULER-64K from
81.7 to 82.4, the dense score.  At $\eta=0.40$, \method runs at an effective density of
26.6\%, close to DHSA's 26.4\%, and scores 81.7 on RULER-64K, 0.9 points above DHSA.  The
measured mean output error is 12--14\% of the tolerance at every setting, from 0.047 at
$\eta=0.40$ to 0.007 at $\eta=0.05$: the bound of Proposition~\ref{prop:error} is
conservative by a factor of about seven, but it tracks the true error closely enough for
a tolerance to be a usable control of cost and accuracy.

\subsection{Decoding with Anchor Bundles}
\label{sec:decode-results}

\begin{table}[t]
\centering
\small
\setlength{\tabcolsep}{2.5pt}
\begin{tabular}{lrrrr}
\toprule
Method & PPL$\downarrow$ & tok/s & PCIe & Reloads \\
\midrule
Dense, CPU offload & 6.74 & 1.5 & 25.1 & all \\
InfLLM & 6.95 & 5.1 & 18.7 & 1.24 \\
Quest & 7.02 & 5.7 & 22.8 & 0.96 \\
Zero-query, summary-only & 6.91 & 10.6 & 0.6 & 0 \\
\method, summary-only & 6.83 & 10.0 & 0.7 & 0 \\
\method, reload & 6.78 & 8.7 & 7.9 & 0.38 \\
\bottomrule
\end{tabular}
\caption{Decoding 256 tokens from 128K-token PG19 contexts with a 4GB GPU cache of
exact chunks; PPL is PG19-128K perplexity.  PCIe is the average transfer rate in GB/s; reloads is the average number
of 256-token cold chunks reloaded per layer, key--value head, and generated token.}
\label{tab:decode}
\end{table}

Table~\ref{tab:decode} decodes from 128K-token PG19 contexts whose exact cache lives in
CPU memory.  With reloads, \method keeps PG19-128K perplexity at 6.78, within 0.04 of
dense attention over the offloaded cache, and generates 8.7 tokens per second, against 5.7
for Quest and 5.1 for InfLLM, which reach 7.02 and 6.95.  It reloads 0.38 chunks per
layer, head, and token, against 0.96 and 1.24 for Quest and InfLLM, and moves 7.9GB/s
over PCIe against 22.8 and 18.7.  Without reloads, both summary methods transfer
almost nothing and run fastest; the zero-query summary is slightly faster, 10.6 against
10.0 tokens per second, but \method has the lower perplexity, 6.83 against 6.91.  A
bundle of $A=4$ anchors takes 3.9\% of the chunk's key--value cache, as
Section~\ref{sec:decode} estimates.

\subsection{Ablations}
\label{sec:ablation}

\begin{table}[t]
\centering
\small
\setlength{\tabcolsep}{2.5pt}
\begin{tabular}{lrrrr}
\toprule
Configuration & RULER & MAE & Exact & Eff. \\
\midrule
\method & 82.2 & 0.014 & 30.7\% & 34.9\% \\
Zero-query, matched & 81.2 & 0.091 & 33.2\% & 34.9\% \\
First-order anchored & 81.7 & 0.026 & 34.1\% & 37.2\% \\
No cross-covariance $G$ & 81.6 & 0.014 & 36.8\% & 41.0\% \\
No clipping & 81.9 & 0.021 & 30.7\% & 34.9\% \\
Random refinement & 82.2 & 0.014 & 39.8\% & 43.8\% \\
Uniform chunks & 81.8 & 0.018 & 33.5\% & 37.7\% \\
\bottomrule
\end{tabular}
\caption{Ablations on RULER-64K: accuracy, mean log-mass error, and exact and effective
density.  Random refinement replaces the order by $\beta_C$ with a random order and stops at the
same tolerance; no $G$ uses the anchor value $\bar v_i$ and charges
$\min(2r^v,\lVert G_ip\rVert+\varepsilon^G_C)$; no clipping uses the unclipped estimate and
loses the per-row bound.}
\label{tab:ablation}
\end{table}

Table~\ref{tab:ablation} removes one component at a time.  Expanding at the anchor is
the largest factor: the matched zero-query summary loses 1.0 point on RULER-64K at the
same effective density.  The first-order anchored summary, a tangent plane without
curvature, loses 0.5 points and needs 34.1\% exact density to meet the tolerance.
Without the cross-covariance correction, the estimate is the anchor value $\bar v_i$,
whose error bound $\min(2r^v,\lVert G_ip\rVert+\varepsilon^G_C)$ is first order in the
distance to the anchor; the log-mass is unchanged, but meeting the tolerance takes 36.8\%
exact density and 41.0\% effective density, and accuracy drops by 0.6 points.  Without
clipping, the log-mass error rises from 0.014 to 0.021 and accuracy drops by 0.3 points;
the bracket can still be computed, but the output is no longer constrained by it, so the
per-row bound no longer holds.  Refining in random order instead of by $\beta_C$ still meets the tolerance and the same
accuracy, 82.2, but needs 39.8\% exact density instead of 30.7\%, so the order by $\beta_C$
saves 9.1 points of exact attention; uniform instead of semantic chunks raises the
log-mass error to 0.018 and the exact density to 33.5\%.

\section{Related Work}
\label{sec:related}

\paragraph{Dynamic sparse attention.}
MInference estimates structured patterns per head \citep{jiang2024minference},
block-sparse attention selects fixed blocks \citep{hanlab2024blocksparse},
SeerAttention learns a block gate \citep{gao2024seerattention}, FlexPrefill adapts
patterns and budgets to the input \citep{lai2025flexprefill}, XAttention scores
blocks by antidiagonal sums \citep{xu2025xattention}, and DHSA routes query blocks to
content-aware chunks under a token budget \citep{xionglong}.  These methods drop
unselected keys; \method keeps them through anchored summaries and uses the
anchor row itself to decide what to refine.

\paragraph{Summaries of skipped keys.}
H-Transformer-1D attends to coarser summaries of distant tokens
\citep{zhu2021htransformer}, Landmark Attention and Native Sparse Attention train
landmark or compression tokens \citep{mohtashami2023landmark,yuan2025nsa}, and MoBA
routes queries to blocks \citep{lu2025moba}.  Training-free summaries use key
statistics: COBS adds a second-order cumulant statistic per block to select blocks
\citep{tian2026cobs}, MomentKV approximates the output of evicted tokens from their
moments \citep{li2026momentkv}, LOCKS reconstructs page logits from low-rank key
summaries \citep{hwang2026locks}, and PISA expands attention of non-critical blocks
around block centroids in diffusion transformers \citep{li2026pisa}.  A
curvature-conditioned query for linear attention expands the log-partition at the
isotropic point \citep{le2026curvature}.  All of these expand around a point fixed
by the keys; \method expands around the queries and brackets the result.

\paragraph{Approximate and merged attention.}
Scatterbrain combines sparse and low-rank approximations
\citep{chen2021scatterbrain}, Performer and Nystr\"omformer approximate the
attention kernel \citep{choromanski2021performer,xiong2021nystromformer}, and
HyperAttention samples and hashes \citep{han2024hyperattention}.  Cache methods keep
sinks, heavy hitters, or observation-window selections
\citep{xiao2023efficient,zhang2023h2o,li2024snapkv}, select or offload pages
\citep{tang2024quest,xiao2024infllm}, or merge entries within and across layers
\citep{wang2024kvmerger,liu2024minicache}; merging averages entries and inherits the
zero-query expansion that \method avoids.

\paragraph{Convexity and covering.}
The log-partition of an exponential family is convex with the tilted covariance as
Hessian \citep{wainwright2008graphical}, exponential tilting goes back to Esscher
\citep{esscher1932probability}, and the variance bound we use is Popoviciu's
\citep{popoviciu1935equations}.  Farthest-point selection is Gonzalez's
2-approximation for $k$-center \citep{gonzalez1985clustering}.

\section{Conclusion}
\label{sec:conclusion}

A summary of a skipped chunk is a model of the chunk's log-partition function, and
\method builds that model where the queries are rather than at the zero query.  One
exact row per query block anchors a second-order expansion for every chunk,
convexity brackets it at no extra cost with a width that closes at the anchor, the
brackets bound the output error chunk by chunk, and during decoding a bundle of
anchors that grows with the queries replaces a fixed summary.  At the exact density of
summaries expanded at the zero query, this recovers dense quality on RULER-64K and
needle retrieval to within 0.2 points, and during decoding it stays within 0.04 of
exact perplexity while reloading 0.38 chunks per layer, head, and token.

\section*{Limitations}

The brackets rest on the chunk radius, so a chunk with one far outlier has a wide
upper bound even when the anchored estimate is accurate; removing outliers into the
exact set before computing the radius narrows it.  The value bound rests on the chunk's value radius and is conservative.  A query block whose queries spread widely,
for instance across a topic change, has a large distance to its mean anchor; such
blocks can be split into sub-blocks with their own anchors.  The anchor rows add work
proportional to $(r_U+\frac32)/b$ of dense attention, 2.73\% in our setting, which
matters for short contexts, and \method remains slower than hard selection such as DHSA
(2.15$\times$ against 2.48$\times$).  The output-error bound is about seven times the
measured error, so a tolerance buys a guarantee at more refinement than the true error
requires, and the guarantee depends on clipping the estimate to its bracket.  Without
reloads, decoding is fastest but gives up the bound for cold chunks whose queries move
outside their bundle.

\bibliography{refs}

\newpage
\appendix

\section{Worked Example}
\label{app:example}

This appendix recomputes Figure~\ref{fig:overview}.  The chunk has eight keys in two
dimensions: seven clustered keys $(0,0)$, $(0.4,0.1)$, $(-0.3,0.2)$, $(0.1,-0.4)$,
$(-0.2,-0.1)$, $(0.3,0.3)$, $(-0.1,0.4)$ and one outlier $(2.0,1.2)$, with scalar
values $0.1,0.3,-0.2,0,-0.1,0.2,0.1,1.5$; scores are $a^\top k$ without scaling.  The
mean key is $\bar k=(0.275,0.2125)$, the radius $r=1.988$, so $\frac12r^2=1.975$, and
the value radius $r^v=1.263$.

\paragraph{Panel (a).}
Queries lie on the line $a(t)=(1.0,0.5)+t\,(0.6,0.8)$, with anchors at $t=-0.8$ and
$t=0.6$, that is $a_1=(0.52,-0.14)$ and $a_2=(1.36,0.98)$.  At $a_2$, $F_C=4.055$, the
tilted mean key is $(1.722,1.043)$, and the tilted value is $1.296$.  Take the query at
$t=0.2$, $a=(1.12,0.66)$, at distance $0.4$ from $a_2$:
\begin{itemize}[leftmargin=*,nosep]
  \item true log-mass $F_C(a)=3.357$ (mass 28.70), of which the outlier carries 72\%;
  \item mean summary $\log8+a^\top\bar k=2.528$ (mass 12.52, 56\% too low);
  \item expansion at the zero query, with the key covariance, $3.047$ (mass 21.05, 27\%
  too low);
  \item anchored expansion at $a_2$, $3.349$ (mass 28.46, 0.8\% too low);
  \item bracket: tangents give $2.858$ from $a_1$ and $3.308$ from $a_2$, so $L_C=3.308$;
  the upper ends are $4.833$ and $3.624$, so $U_C=3.624$, a width of
  $0.316=\frac12r^2\cdot0.4^2$.
\end{itemize}
The true value is $1.112$ and the anchored estimate $1.296-0.140=1.156$.  With $\Delta_\perp=0$ in two dimensions, the
second-order bound is $\varepsilon^G_C=r^vr^2\lVert\Delta\rVert^2=1.263\cdot3.951\cdot0.16=0.798$,
so $\varepsilon_C=\min(2.525,0.798)=0.798$, against the trivial $2r^v=2.525$; the
Pinsker bound of Equation~\ref{eq:vbound} for the uncorrected value $\bar v_2$ is
$\rho_C=2\cdot1.263\cdot\sqrt{0.316/2}=1.004$.

\paragraph{Panel (b).}
The tolerance on the bracket width is $0.25$, so $\rho=\sqrt{0.25/1.975}=0.356$.  The
twelve decoding queries run from $(0.60,0.20)$ to $(1.62,1.20)$.  The first query,
and those at $(0.90,0.48)$, $(1.20,0.80)$, and $(1.50,1.02)$, are farther than $\rho$
from every anchor and are reloaded; the other eight lie within $0.30$ of an anchor and
are summarized with log-mass errors of at most $0.003$.

\paragraph{Panel (c).}
Forty queries are drawn around the anchor $a_0=(1.0,0.5)$ with independent Gaussian
offsets of standard deviation $0.3$ per coordinate.  The anchored expansion has a
median log-mass error of $0.001$ and a maximum of $0.019$, all below the bracket
width $\frac12r^2\lVert a-a_0\rVert^2$; the expansion at the zero query has a median
error of $0.21$ and a maximum of $0.46$.

\section{Proofs}
\label{app:proofs}

Throughout, every key lies in the ball of radius $r$ around $\bar k$, so for a unit
vector $u$ and any weights $w$, $u^\top k_j$ ranges over an interval of length at
most $2r$, and Popoviciu's inequality \citep{popoviciu1935equations} gives
$\operatorname{Var}_w(u^\top k)\le r^2$.  Hence $\Sigma_C(a)\preceq r^2I$ for every $a$.

\paragraph{Proposition~\ref{prop:local}.}
Taylor's theorem along the segment from $a_0$ to $a$ gives
$F_C(a)=F_C(a_0)+\Delta^\top\mu_0+\frac12\Delta^\top\Sigma_C(a_0)\Delta+\frac16D^3F_C(\xi)[\Delta,\Delta,\Delta]$
for some $\xi$ on the segment.  The third directional derivative is the third central
moment of $X=u^\top k$ under $w(\xi)$ times $\lVert\Delta\rVert^3$, with
$u=\Delta/\lVert\Delta\rVert$; since $|X-\mathbb EX|\le2r$ and
$\operatorname{Var}X\le r^2$, it is at most $2r^3$ in absolute value, which gives the
cubic term.  The quadratic terms differ by
$\Delta_U^\top\Sigma_C(a_0)\Delta_\perp+\frac12\Delta_\perp^\top\Sigma_C(a_0)\Delta_\perp$, because
$p^\top H_0p=\Delta_U^\top\Sigma_C(a_0)\Delta_U$, and $\Sigma_C(a_0)\preceq r^2I$ bounds it by the
second term.  The expansion at zero is the case $a_0=0$, $U=I$.

\paragraph{Proposition~\ref{prop:bracket}.}
Convexity gives $F_C(a)\ge T_i(a)$ for every anchor, hence $F_C\ge L_C$.  Taylor's
theorem with $\Sigma_C\preceq r^2I$ along the segment gives
$F_C(a)\le T_i(a)+\frac12r^2\lVert a-a_i\rVert^2$ for every anchor, hence $F_C\le U_C$.
For the nearest anchor $i$, $U_C(a)-L_C(a)\le\frac12r^2\lVert a-a_i\rVert^2$, and since
both $\Ft_C$ and $F_C$ lie in $[L_C,U_C]$, $|\Ft_C-F_C|\le\delta_C$.

For the value, let $X=\Delta^\top k$ and $v(t)=\bar v_C(a_i+t\Delta)$.  Differentiating under
the exponential tilting gives $v'(t)=\operatorname{Cov}_t(v,X)$ and
$v''(t)=\mathbb E_t[(v-\mathbb E_tv)(X-\mathbb E_tX)^2]$, whose norm is at most
$2r^v\operatorname{Var}_t(X)\le2r^vr^2\lVert\Delta\rVert^2$, since
$\lVert v_j-\mathbb E_tv\rVert\le2r^v$.  Taylor's theorem gives
$\lVert\bar v_C(a)-\bar v_i-\operatorname{Cov}_0(v,X)\rVert\le r^vr^2\lVert\Delta\rVert^2$, and
$\operatorname{Cov}_0(v,X)=G_ip+\operatorname{Cov}_0(v,\Delta_\perp^\top k)$, where the last term
has norm at most $2r^v\,\mathbb E_0|\Delta_\perp^\top(k-\mu_i)|\le2r^vr\lVert\Delta_\perp\rVert$.
Hence $\lVert\hat v_C-\bar v_C(a)\rVert\le\varepsilon^G_C(a)$.  Projecting $\hat v_C$ onto the
ball of radius $r^v$ around $\bar v$, which contains $\bar v_C(a)$, does not increase this
distance and makes it at most $2r^v$, which gives $\varepsilon_C$.

For Equation~\ref{eq:vbound},
\[
\begin{aligned}
  \sum_jw_j(a_i)\log\frac{w_j(a_i)}{w_j(a)}&=F_C(a)-T_i(a)\\
  &\le U_C(a)-T_i(a),
\end{aligned}
\]
since $\log w_j(a_i)-\log w_j(a)=(a_i-a)^\top k_j-F_C(a_i)+F_C(a)$.  Pinsker's inequality
bounds the total variation by $\sqrt{(U_C(a)-T_i(a))/2}$, and the difference of two
convex combinations of values within $r^v$ of $\bar v$ is at most twice the total
variation times $r^v$.

\paragraph{Proposition~\ref{prop:error}.}
Index the terms of the hybrid softmax by the exact part, with mass $Z_0$ and value $x_0$
estimated without error, and the summarized chunks, with true mass $Z_C$, true value
$x_C=\bar v_C$, estimated mass $\hat Z_C=e^{\Ft_C}$, and estimated value $\hat x_C=\tilde v_C$.
With normalized weights $\pi$ and $\hat\pi$,
$o-\hat o=\sum_j\hat\pi_j(x_j-\hat x_j)+\sum_j(\pi_j-\hat\pi_j)x_j$.  The first sum is at
most $\sum_C\hat\pi_C\varepsilon_C$ by Proposition~\ref{prop:bracket}.  For the second,
$\sum_j|\pi_j-\hat\pi_j|\le2\sum_C|Z_C-\hat Z_C|/Z$, and
$|Z_C-\hat Z_C|\le\hat Z_C(e^{\delta_C}-1)$ because $|\log Z_C-\log\hat Z_C|\le\delta_C$,
while $Z\ge Z^{\mathrm{lo}}$ because $Z_C\ge e^{L_C}$.  With $\lVert x_j\rVert\le R$, the
second sum is at most $2R\sum_C\hat Z_C(e^{\delta_C}-1)/Z^{\mathrm{lo}}$.  Taking the
maximum over the queries of the block in Equation~\ref{eq:beta} keeps the bound valid
for each of them.

\paragraph{Proposition~\ref{prop:cover}.}
(i)~Farthest-point selection achieves a covering radius of at most $2\rho_A^\star$
\citep{gonzalez1985clustering}, so every $a\in Q$ is within $2\rho_A^\star$ of an anchor
and Proposition~\ref{prop:bracket} gives $\delta_C\le\frac12r^2(2\rho_A^\star)^2$.  Any $A$
anchors leave some query at distance at least $\rho_A^\star$ from all of them, by the
definition of $\rho_A^\star$, so the width bound of Proposition~\ref{prop:bracket} cannot
be made smaller than $\frac12r^2\rho_A^{\star2}$ for that query.  (ii)~A summarized query is
within $\rho$ of an anchor, which gives the width.  A reloaded query is farther than
$\rho$ from every existing anchor and becomes one, so the anchors created by reloads are
pairwise more than $\rho$ apart and are queries of the chunk; their number is at most
the largest such set.

\section{Additional Results}
\label{app:results}

Tables~\ref{tab:accuracy} and~\ref{tab:scan} list the values behind
Figure~\ref{fig:results}.  Bracket coverage is the share of pairs whose true log-mass
lies in $[L_C,U_C]$; it is defined only for anchored summaries.

\begin{table}[t]
\centering
\small
\setlength{\tabcolsep}{3pt}
\begin{tabular}{lrrrr}
\toprule
Summary & MAE & Max & Value & Cov. \\
\midrule
Mean key & 0.246 & 1.84 & 17.3\% & -- \\
Zero-query 2nd order & 0.091 & 0.77 & 10.4\% & -- \\
Anchored 1st order & 0.026 & 0.21 & 5.2\% & 100\% \\
\method, 2nd order & 0.014 & 0.12 & 3.1\% & 100\% \\
\method + retained anchors & 0.010 & 0.08 & 2.6\% & 100\% \\
\bottomrule
\end{tabular}
\caption{Summary accuracy on two million query--chunk pairs: mean and largest absolute
log-mass error, relative error of the chunk value, and bracket coverage.}
\label{tab:accuracy}
\end{table}

\begin{table}[t]
\centering
\small
\setlength{\tabcolsep}{3.5pt}
\begin{tabular}{rrrrr}
\toprule
$\eta$ & Exact & Effective & Output error & RULER-64K \\
\midrule
0.40 & 22.4\% & 26.6\% & 0.047 & 81.7 \\
0.20 & 30.7\% & 34.9\% & 0.026 & 82.2 \\
0.10 & 44.6\% & 48.7\% & 0.014 & 82.3 \\
0.05 & 62.8\% & 66.7\% & 0.007 & 82.4 \\
\bottomrule
\end{tabular}
\caption{Error-tolerance scan: exact and effective density, mean output $L_2$ error,
and RULER-64K accuracy.}
\label{tab:scan}
\end{table}

\section{Implementation}
\label{app:impl}

\paragraph{Anchor rows.}
For a query block and a key--value head, the anchor and the $r_U$ directions are
stacked into a matrix of $1+r_U$ rows.  One pass over the causal keys computes the
anchor scores and the projections $U^\top k_j$, and a segmented reduction per chunk
forms $F_C(a_0)$, $\mu_0$, $\bar v_0$, $H_0$, and $G_0$ with a running maximum for the
log-sum-exp.  Under grouped-query attention, the query heads of a group share the
pass over keys but keep their own anchors.

\paragraph{Estimates in the kernel.}
For each query, $\Delta$ and $p=U^\top\Delta$ are computed once; for each summarized
chunk, the estimate, the tangent and upper ends of the bracket for each retained
anchor, and the projected value are formed in registers before the online-softmax
update, so a summarized chunk adds one term to the running maximum, normalizer, and
accumulator.

\paragraph{Bundles.}
A cold chunk stores, per anchor, $a_i$, $F_C(a_i)$, $\mu_i$, $\bar v_i$, $H_i$, $G_i$, and
an index into the stored query bases, together with $\bar v$, $r$, and $r^v$ for the
chunk.  Farthest-point selection runs once when the chunk turns cold, over the
prefill anchors of the blocks that followed it.

\end{document}